\pdfoutput=1

\documentclass{article}

\usepackage{microtype}
\usepackage{graphicx}
\usepackage{subcaption}
\usepackage{booktabs} 
\usepackage{colortbl}
\usepackage{multirow}

\usepackage{hyperref}

\usepackage[preprint]{icml2027}

\usepackage{amsmath}
\usepackage{amssymb}
\usepackage{mathtools}
\usepackage{amsthm}

\usepackage[capitalize,noabbrev]{cleveref}

\theoremstyle{plain}

\theoremstyle{definition}

\theoremstyle{remark}

\usepackage[textsize=tiny]{todonotes}

\icmltitlerunning{Looking Is Not Using: Training-Free LLM Reranking via OV-Circuit Attribution}

\begin{document}

\twocolumn[
  \icmltitle{Looking Is Not Using: Training-Free LLM Reranking via OV-Circuit Attribution}



  \icmlsetsymbol{equal}{*}

  \begin{icmlauthorlist}
    \icmlauthor{Yixuan Tang}{hkust}
    \icmlauthor{Yi Yang}{hkust}
  \end{icmlauthorlist}

  \icmlaffiliation{hkust}{The Hong Kong University of Science and Technology}

  \icmlcorrespondingauthor{Yixuan Tang}{ytangch@connect.ust.hk}
  \icmlcorrespondingauthor{Yi Yang}{imyiyang@ust.hk}

  \icmlkeywords{Machine Learning, ICML}

  \vskip 0.3in
]



\printAffiliationsAndNotice{}  

\begin{abstract}
Retrieved passages are relevant to a query when they provide the information needed to answer it. Existing training-free LLM rerankers estimate this relevance from query-key (QK) attention scores, assuming that passages receiving higher attention are more relevant. However, QK attention only reflects where the model looks and often favors passages that repeat query terms, whereas the information actually used to form the answer passes through the output-value (OV) circuit. In this work, we propose \textbf{OVHead}, a training-free reranking framework that measures how much each passage contributes to the model's answer through the OV circuit. At test time, OVHead prompts a frozen LLM to generate a brief answer, obtains an answer direction by comparing hidden states with and without the passages, and scores each passage using the positive OV projections of selected attention heads. Experiments across three open-weight LLMs on BEIR and BRIGHT-Pro show that OVHead consistently outperforms training-free baselines in both single-turn reranking and multi-round agentic search, and surpasses strong supervised rerankers on dense retrieval candidates. Overall, our findings show that measuring what an LLM uses, rather than where it looks, offers a faithful signal for training-free reranking.
\end{abstract}

\section{Introduction}
\label{sec:intro}
Large language models (LLMs) increasingly rely on external information to answer knowledge-intensive questions and perform complex reasoning tasks. A central challenge in retrieval-augmented generation and multi-round agentic search is identifying which retrieved passages provide the information necessary to answer a query.
Passage reranking addresses this challenge by refining initial retrieval results before they are passed to downstream LLMs~\citep{thakur2021beir,zhao2026brightpro}. Standard pipelines rely on supervised rerankers~\citep{chen2024m3,zhang2025qwen3emb}, which require large labeled datasets and often degrade under distribution shift~\citep{su2025bright}. To avoid task-specific training, recent work uses frozen LLMs directly as training-free rerankers. Rather than slowly generating a ranked list of passage IDs~\citep{sun2023rankgpt}, attention-based rerankers score all candidate passages at once using the model's attention weights~\citep{chen2025icr,zhang2025qrhead,tran2025core}.

\begin{figure*}[t]
  \centering
  \includegraphics[width=\textwidth]{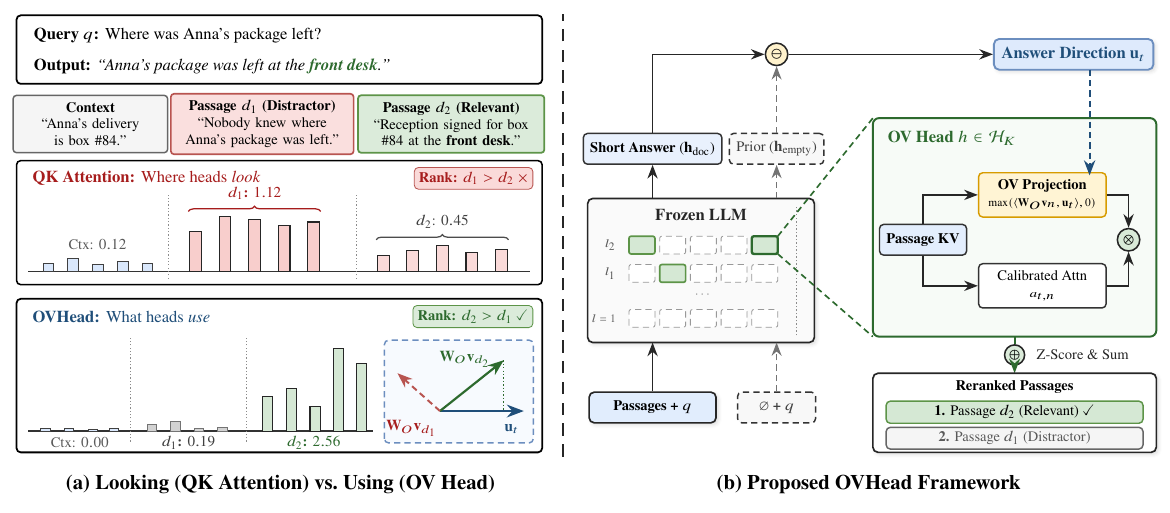}
  \vspace{-0.1in}
  \caption{Overview of OVHead. (a)~QK attention ranks the distractor $d_1$ above the relevant passage $d_2$ due to heavy word overlap with the query, whereas OVHead ranks $d_2$ first by measuring what heads actually write toward the answer. (b)~OVHead derives the answer direction from the hidden-state difference with and without passages, and scores each passage by selected heads' OV updates along it.}
  \label{fig:overview}
\end{figure*}

Specifically, these methods place all candidate passages before the query in one prompt and score each passage by the query-key (QK) attention it receives from the query tokens. This approach assumes that the LLM attends most to relevant passages. In practice, however, surface word overlap easily misleads attention weights~\citep{tian2026reattn}. Consider the example in \cref{fig:overview}a, where the query asks: ``Anna's delivery is box \#84. Where was Anna's package left?'' A distractor passage states ``Nobody knew where Anna's package was left,'' while the relevant passage states ``Reception signed for box \#84 at the front desk.'' Because the distractor repeats words from the query, it receives much higher attention than the relevant passage and is ranked above it. Yet when we prompt the same frozen LLM to answer the query from these passages, it ignores the distractor and correctly outputs ``front desk.''

This happens because each Transformer attention head has two distinct circuits~\citep{elhage2021mathematical}. The QK circuit computes a scalar attention weight for each input token, while the output-value (OV) circuit transforms each token into an OV vector. The head then multiplies each OV vector by its QK weight and adds these weighted OV vectors to the hidden state to predict the output tokens~\citep{kobayashi2020attention,ferrando2022alti,cunningham2026contribution}. In the example above, the distractor receives high QK attention, but its weighted OV vectors contribute almost nothing to predicting ``front desk.'' By contrast, those from the relevant passage carry the needed information into the hidden state to form that answer. This suggests scoring each passage by how much its weighted OV vectors contribute to the model's answer.

However, turning this idea into a reranker faces two challenges. First, to measure whether a weighted OV vector helps produce the answer, we need the hidden state corresponding to that answer. Prior work obtains this state from a known reference answer~\citep{gema2026locos}, which is unavailable in reranking tasks. Even if we prompt the LLM to generate its own answer, the resulting hidden state mixes information from the passages with the model's prior knowledge. Second, even in a relevant passage, only a few tokens state the answer. Many surrounding tokens are unrelated, and their OV vectors often point away from this hidden state, producing negative scores~\citep{cunningham2026contribution}. Simply summing scores across the whole passage lets these negative values offset the positive scores from the few answer tokens.

To address both challenges, we propose OVHead\footnote{Code: \url{https://github.com/yixuantt/OVHead}.}, a training-free reranker that scores passages through the OV circuit of selected attention heads in a frozen LLM (\cref{fig:overview}b). Given the candidate passages and query, OVHead first prompts the LLM to generate a brief one-sentence answer. It then takes the difference between the answer's hidden states with and without the passages, removing prior knowledge to keep only what the passages contribute. Each attention head computes the inner product between its weighted OV vectors and this difference vector, and sums only the positive values across each passage so that unrelated tokens cannot reduce the score.

Because only a small subset of attention heads in an LLM gathers information across passages~\citep{wu2025retrieval,zhang2025qrhead}, OVHead selects the most informative heads once using a small labeled calibration set. Specifically, it evaluates all heads with the score above and keeps the few heads that rank relevant passages highest. On new queries, OVHead ranks candidate passages by summing the scores from only these selected heads. Since encoding the candidate passages dominates inference time, generating a brief answer and comparing hidden states add minimal latency over attention-only baselines.

We evaluate OVHead across three open-weight LLM families (3B to 8B parameters) on two benchmarks: BEIR~\citep{thakur2021beir} for general-domain retrieval and BRIGHT-Pro~\citep{zhao2026brightpro} for reasoning-intensive retrieval with little word overlap. Across all three backbones, OVHead achieves the highest average NDCG@10 among training-free baselines on both BEIR (by up to 4.1 points over QK baselines) and BRIGHT-Pro (by up to 3.3 points). In multi-round agentic search on BRIGHT-Pro, OVHead also improves evidence retrieval over both training-free and supervised baselines.

Further analysis examines the attention heads selected by OVHead. Across model families, roughly half of the OV-selected heads differ from QK-selected heads and lie in deeper middle-to-upper layers. Disabling these OV-selected heads degrades next-token prediction more strongly than disabling QK-selected heads, confirming their direct role in forming the answer. Overall, these results show that a small set of deeper attention heads passes answer-relevant evidence through the OV circuit and provides an effective signal for training-free reranking.

\section{Related Work}

\textbf{Training-Free LLM Reranking.}
Pretrained LLMs can rerank retrieved passages directly without task-specific training. Early methods such as RankGPT~\citep{sun2023rankgpt} prompt the model to generate a ranked list of passage IDs, which is slow and sensitive to input order. To avoid list generation, ICR~\citep{chen2025icr} processes all candidates in one forward pass and scores each passage by the query-to-passage attention it receives, calibrated with a null query. Follow-up work finds that only a few heads are useful for ranking: QRHead~\citep{zhang2025qrhead} and CoRe-R~\citep{tran2025core} select these heads offline on a small calibration set, while RouteHead~\citep{tian2026routehead} chooses heads per query. All of these methods score passages from query-to-passage attention weights when encoding the query. However, attending to a passage does not mean the model actually uses its content to answer the query. OVHead differs from these methods in that we prompt the model to generate a brief answer and measure how much each passage contributes to that answer through the output-value (OV) circuit.

\textbf{Retrieval Heads and OV-Circuit Attribution.}
Mechanistic studies show that LLMs rely on a small subset of ``retrieval heads'' to gather information from long contexts~\citep{wu2025retrieval}, with different heads activating across generation steps~\citep{lin2026dynamic}. Most of these studies identify retrieval heads solely from attention weights, which only reflect where a head reads. Earlier analyses of Transformers show that the information a head actually passes forward is determined instead by its transformed value vectors in the OV circuit~\citep{kobayashi2020attention,ferrando2022alti,cunningham2026contribution}. Following this insight, LOCOS~\citep{gema2026locos} detects non-literal retrieval heads by measuring how much each head's OV output contributes to a ground-truth answer token. Because LOCOS requires knowing the ground-truth answer in advance, it is limited to post-hoc model analysis. OVHead instead extracts an answer direction from a brief generated answer by contrasting hidden states with and without the retrieved passages, while keeping only positive token contributions across each passage. This allows us to apply OV attribution directly to reranking at test time.

\section{OVHead: Reranking via OV-Circuit Attribution}
\label{sec:method}

We first state the problem setup and review how attention heads read and write information in Transformers (\cref{sec:prelim}), and then present the OVHead framework (\cref{fig:overview}; \cref{sec:ovhead}).

\subsection{Problem Setup and Preliminaries}
\label{sec:prelim}

\paragraph{Problem Setup.}
Given a query $q$ and $M$ candidate passages $\mathcal{D} = \{d_1, \dots, d_M\}$, our goal is to compute a relevance score $S(d_i)$ for each passage using a frozen LLM. Following existing attention-based rerankers~\citep{chen2025icr,zhang2025qrhead}, we place all candidate passages before the query in a single prompt $[d_1; \dots; d_M; q]$, denoted as $[\mathcal{D}; q]$.

\paragraph{QK and OV Circuits in Self-Attention.}
Let $\mathcal{H}$ denote the set of all attention heads in the LLM. At token position $t$, each head $h \in \mathcal{H}$ updates the model's hidden state in $\mathbb{R}^d$ by adding $\mathbf{W}_O^{(h)}\big(\sum_n a_{t,n}^{(h)}\mathbf{v}_n^{(h)}\big)$~\citep{vaswani2017attention}, where $a_{t,n}^{(h)} \ge 0$ is the attention weight from position $t$ to token $n$, $\mathbf{v}_n^{(h)}$ is the value vector of token $n$, and $\mathbf{W}_O^{(h)}$ is the head's output projection matrix. By linearity, this update decomposes into a sum over input tokens~\citep{kobayashi2020attention,ferrando2022alti}, where each token $n \in d_i$ contributes a weighted OV vector:
\begin{equation}
  \mathbf{z}_{t,n}^{(h)} = a_{t,n}^{(h)}\,\mathbf{W}_O^{(h)}\mathbf{v}_n^{(h)} \in \mathbb{R}^d.
  \label{eq:ov_write}
\end{equation}
In the Transformer circuits view~\citep{elhage2021mathematical}, the QK circuit computes the scalar weight $a_{t,n}^{(h)}$ (where the head looks), while the OV circuit computes the OV vector $\mathbf{W}_O^{(h)}\mathbf{v}_n^{(h)}$ (what the head writes to the hidden state).

Because $\mathbf{z}_{t,n}^{(h)}$ adds linearly to the hidden state, its contribution toward an answer vector $\mathbf{u} \in \mathbb{R}^d$ is measured by the inner product $\langle \mathbf{z}_{t,n}^{(h)}, \mathbf{u} \rangle = a_{t,n}^{(h)}\langle \mathbf{W}_O^{(h)}\mathbf{v}_n^{(h)}, \mathbf{u} \rangle$~\citep{elhage2021mathematical,gema2026locos}. High attention $a_{t,n}^{(h)}$ alone does not imply a positive contribution, since $\mathbf{W}_O^{(h)}\mathbf{v}_n^{(h)}$ can have near-zero norm on sink tokens~\citep{kobayashi2020attention,xiao2024streamingllm} or point away from $\mathbf{u}$ on distractors~\citep{tian2026reattn,cunningham2026contribution}. Token $n$ helps produce the answer only when both $a_{t,n}^{(h)}$ and $\langle \mathbf{W}_O^{(h)}\mathbf{v}_n^{(h)}, \mathbf{u} \rangle$ are positive (\cref{fig:overview}a).

\subsection{The OVHead Framework}
\label{sec:ovhead}

OVHead centers on a scoring function $f(h, d_i)$ that measures how much attention head $h \in \mathcal{H}$ uses passage $d_i \in \mathcal{D}$ to produce the answer (\cref{fig:overview}b). Because only a small subset of heads gathers information across passages~\citep{wu2025retrieval}, we first evaluate $f(h, d_i)$ across all heads on a small labeled calibration set to select the most informative heads. On new queries, we rank $\mathcal{D}$ by summing $f(h, d_i)$ over only these selected heads.

\paragraph{Estimating the Answer Direction.}
Because reranking provides only $(q, \mathcal{D})$ without a reference answer, we first prompt the LLM with $[\mathcal{D}; q]$ to answer $q$ in one concise sentence, generating up to $T$ tokens $y_{1:T}$ ($T = 16$ in our experiments; prompt template in Appendix~\ref{app:prompt}). At each generation step $t$, let $\mathbf{h}_{\mathrm{doc},t} \in \mathbb{R}^d$ be the final-layer hidden state predicting $y_t$ from $[\mathcal{D}; q; y_{<t}]$, and let $\mathbf{h}_{\mathrm{empty},t} \in \mathbb{R}^d$ be the corresponding state from $[q; y_{<t}]$ without the passages. Because $\mathbf{h}_{\mathrm{empty},t}$ reflects what the LLM predicts from $q$ and its own prior knowledge alone, the difference $\mathbf{h}_{\mathrm{doc},t} - \mathbf{h}_{\mathrm{empty},t}$ isolates the information contributed by $\mathcal{D}$. Normalizing this difference gives the unit answer direction at step $t$:
\begin{equation}
  \mathbf{u}_t = \frac{\mathbf{h}_{\mathrm{doc},t} - \mathbf{h}_{\mathrm{empty},t}}{\|\mathbf{h}_{\mathrm{doc},t} - \mathbf{h}_{\mathrm{empty},t}\|_2}.
  \label{eq:answer_dir}
\end{equation}

\paragraph{Computing the Head-Passage Score $f(h, d_i)$.}
Given the answer direction $\mathbf{u}_t$, we project the weighted OV vector $\mathbf{z}_{t,n}^{(h)}$ of each token $n \in d_i$ (\cref{eq:ov_write}) onto $\mathbf{u}_t$, keep only positive values, sum over $n \in d_i$, and average across the $T$ answer steps:
\begin{equation}
  f(h, d_i) = \frac{1}{T}\!\sum_{t=1}^T\!\sum_{n \in d_i} a_{t,n}^{(h)}\max\!\big(\langle \mathbf{W}_O^{(h)}\mathbf{v}_n^{(h)}\!, \mathbf{u}_t \rangle, 0\big).
  \label{eq:head_score}
\end{equation}
Applying $\max(\cdot, 0)$ discards negative inner products, preventing unrelated tokens in a passage from offsetting the positive contributions of answer tokens~\citep{cunningham2026contribution}. In practice, we skip stopword and punctuation steps when averaging over $t$. Following prior attention-based rerankers~\citep{chen2025icr,zhang2025qrhead}, we also subtract each token's baseline attention on $[\mathcal{D}; \text{\texttt{"N/A"}}]$ from $a_{t,n}^{(h)}$ (clipped at zero) to remove query-independent attention. Finally, we standardize $f(h, d_i)$ to zero mean and unit variance across $\mathcal{D}$ for each head so that all heads share a common scale in \cref{eq:offline_stage,eq:online_stage}.

\paragraph{Head Selection and Passage Reranking.}
We select informative heads once using a small set of labeled calibration queries. For each query with relevant passages $\mathcal{G} \subset \mathcal{D}$, we apply a softmax to $\{f(h, d_j)\}_{j=1}^M$ across $\mathcal{D}$ and sum the resulting probabilities on $\mathcal{G}$~\citep{tran2025core}:
\begin{equation}
  R(h) = \sum_{d_i \in \mathcal{G}} \frac{\exp(f(h, d_i))}{\sum_{j=1}^M \exp(f(h, d_j))}.
  \label{eq:offline_stage}
\end{equation}
A larger $R(h)$ means head $h$ ranks relevant passages higher than distractors. Averaging $R(h)$ over the calibration queries, we keep the top-$K$ heads $\mathcal{H}_K \subset \mathcal{H}$. On a new query, we score each candidate passage by summing $f(h, d_i)$ over $\mathcal{H}_K$:
\begin{equation}
  S(d_i) = \sum_{h \in \mathcal{H}_K} f(h, d_i),
  \label{eq:online_stage}
\end{equation}
and rank $\mathcal{D}$ in descending order of $S(d_i)$.
\section{Experiments}
\label{sec:experiments}

We evaluate OVHead across standard and reasoning-intensive reranking benchmarks (\cref{sec:main_results}), multi-round agentic search (\cref{sec:agentic}), mechanistic analyses of selected heads (\cref{sec:mechanistic}), and ablation and supervised comparisons (\cref{sec:ablations}).

\subsection{Experimental Setup}
\label{sec:exp_setup}

\paragraph{Benchmarks and Metrics.}
In all main experiments, we rerank the top-100 passages retrieved by BM25~\citep{robertson2009bm25} across two benchmark suites:
(1) Standard reranking: we evaluate on 11 datasets from BEIR~\citep{thakur2021beir} covering biomedical, scientific, financial, news, fact-checking, and open-domain QA tasks (TREC-COVID, DBPedia, NQ, NFCorpus, FEVER, SciFact, SciDocs, FiQA, MS~MARCO, TREC-News, and Robust04), and report NDCG@10.
(2) Reasoning-intensive reranking: we evaluate on all seven domains of BRIGHT-Pro~\citep{zhao2026brightpro}, where relevant passages share minimal keyword overlap with the query and cover distinct reasoning aspects. We report NDCG@10, aspect-diversified $\alpha$-NDCG@10, and aspect recall (A-Recall@10).

\paragraph{Backbones and Baselines.}
We test three frozen open-weight LLMs spanning different model families and parameter scales: SmolLM3-3B~\citep{bakouch2025smollm3}, Qwen3-4B-Instruct-2507~\citep{yang2025qwen3} (hereafter Qwen3-4B-Instruct), and Llama-3.1-8B-Instruct~\citep{grattafiori2024llama3}. On each backbone, we compare OVHead against four training-free LLM reranking baselines: (i) ICR~\citep{chen2025icr}, which sums null-calibrated QK attention across all attention heads; (ii) QRHead~\citep{zhang2025qrhead}, which selects $K$ heads by query-level NDCG@10 on calibrated QK attention; (iii) CoRe-R~\citep{tran2025core}, which selects $K$ heads via contrastive softmax scoring on QK attention; and (iv) LOCOS~\citep{gema2026locos}, adapted to test-time reranking by selecting $K$ heads and summing signed OV projections onto the output token embeddings of $y_{1:T}$ across each passage.

\paragraph{Implementation Details.}
All head-selection methods use $K = 16$ heads. For each backbone, we select heads once on the held-out Natural Questions set from \citet{zhang2025qrhead} and use the same selected heads across all 11 BEIR datasets. Because BRIGHT-Pro has no separate training split, we hold out 20 queries per domain to select heads for all methods, and evaluate on the remaining 599 queries. Each candidate passage is truncated to 400 words. OVHead adds minimal latency overhead over attention-only baselines (12.16~s vs.\ 11.23--11.53~s per query on Qwen3-4B-Instruct; see Appendix~\ref{app:efficiency}).

\begin{table*}[t]
  \centering
  \caption{Standard reranking results (NDCG@10 $\times 100$) across 11 BEIR benchmarks on BM25 top-100 passages ($K = 16$ heads selected on NQ). The best score per backbone is in \textbf{bold}.}
  \label{tab:main_beir}
  \small
  \setlength{\tabcolsep}{4.5pt}
  \renewcommand{\arraystretch}{1.1}
  \resizebox{\textwidth}{!}{%
  \begin{tabular}{lcccccccccccc}
    \toprule
    Method & Covid & DBPedia & NQ & NFCorp. & FEVER & SciFact & SciDocs & FiQA & MSMARCO & News & Robust04 & Avg. \\
    \midrule
    BM25 & 59.47 & 31.80 & 29.65 & 32.18 & 64.92 & 67.89 & 16.00 & 22.98 & 22.18 & 54.60 & 46.08 & 40.70 \\
    \midrule
    \multicolumn{13}{l}{\textit{SmolLM3-3B}} \\
    ICR & 61.30 & 27.92 & 38.56 & 32.91 & 79.33 & 71.81 & 16.84 & 27.74 & 21.07 & 56.63 & 49.52 & 43.97 \\
    QRHead & 64.54 & 26.16 & 41.93 & 32.38 & 79.75 & 72.96 & 16.86 & 32.37 & 19.48 & 56.52 & 53.27 & 45.11 \\
    CoRe-R & 65.07 & 26.53 & 41.10 & 32.74 & 79.72 & \textbf{73.61} & 16.71 & 33.11 & 19.82 & 55.94 & 53.78 & 45.28 \\
    LOCOS & 70.88 & 34.09 & 51.15 & 34.20 & 80.44 & 69.28 & 17.30 & 31.87 & \textbf{27.23} & 57.13 & 55.12 & 48.06 \\
    OVHead & \textbf{72.04} & \textbf{34.49} & \textbf{54.93} & \textbf{34.47} & \textbf{80.81} & 72.18 & \textbf{17.89} & \textbf{33.94} & 27.18 & \textbf{58.86} & \textbf{55.79} & \textbf{49.33} \\
    \midrule
    \multicolumn{13}{l}{\textit{Qwen3-4B-Instruct}} \\
    ICR & 70.79 & 35.28 & 53.48 & 32.93 & \textbf{84.55} & 74.65 & 18.30 & 32.80 & 29.59 & 55.79 & 52.48 & 49.15 \\
    QRHead & 77.03 & 37.35 & 58.51 & 35.45 & 84.34 & 76.79 & 19.17 & 37.64 & \textbf{31.76} & 58.52 & 61.12 & 52.52 \\
    CoRe-R & 76.01 & 36.26 & 57.58 & 35.62 & 83.66 & 76.61 & \textbf{19.29} & \textbf{38.15} & 31.36 & 59.17 & 61.30 & 52.27 \\
    LOCOS & 75.25 & 36.88 & 56.13 & 34.54 & 82.87 & 71.95 & 17.75 & 34.24 & 30.79 & 62.52 & 60.76 & 51.24 \\
    OVHead & \textbf{80.36} & \textbf{39.27} & \textbf{60.24} & \textbf{35.71} & 82.30 & \textbf{77.24} & 18.31 & 36.57 & 31.64 & \textbf{63.70} & \textbf{62.44} & \textbf{53.44} \\
    \midrule
    \multicolumn{13}{l}{\textit{Llama-3.1-8B-Instruct}} \\
    ICR & 71.92 & 35.60 & 53.00 & 34.55 & \textbf{84.73} & 74.79 & 18.77 & 35.59 & 28.44 & 60.52 & 56.22 & 50.37 \\
    QRHead & 77.03 & 35.66 & 56.25 & \textbf{35.33} & 83.72 & \textbf{75.39} & 19.18 & 38.41 & 30.40 & 61.57 & 57.50 & 51.86 \\
    CoRe-R & 75.50 & 32.86 & 53.72 & 34.07 & 81.52 & 74.63 & 18.39 & 38.26 & 27.86 & 59.09 & 55.89 & 50.16 \\
    LOCOS & 72.75 & 37.53 & 57.92 & 34.19 & 81.36 & 71.90 & 18.86 & 36.93 & 30.09 & 64.21 & 56.60 & 51.12 \\
    OVHead & \textbf{78.95} & \textbf{38.94} & \textbf{60.28} & 34.56 & 82.74 & 75.07 & \textbf{19.41} & \textbf{39.38} & \textbf{32.42} & \textbf{64.35} & \textbf{60.25} & \textbf{53.30} \\
    \bottomrule
  \end{tabular}%
  }
\end{table*}

\begin{table}[t]
  \centering
  \caption{Reasoning-intensive reranking on BRIGHT-Pro on BM25 top-100 passages. The best score per backbone is in \textbf{bold}.}
  \label{tab:bright_pro}
  \small
  \setlength{\tabcolsep}{5.5pt}
  \renewcommand{\arraystretch}{1.08}
  \resizebox{\columnwidth}{!}{%
  \begin{tabular}{llccc}
    \toprule
    Backbone & Method & NDCG@10 & $\alpha$-NDCG@10 & A-Rec@10 \\
    \midrule
    -- & BM25 & 33.40 & 35.27 & 41.35 \\
    \midrule
    \multirow{5}{*}{SmolLM3-3B} & ICR & 36.53 & 38.40 & 46.46 \\
     & QRHead & 40.25 & 41.88 & 50.17 \\
     & CoRe-R & 39.66 & 41.35 & 49.98 \\
     & LOCOS & 37.46 & 39.28 & 47.56 \\
     & OVHead & \textbf{41.62} & \textbf{43.34} & \textbf{51.42} \\
    \midrule
    \multirow{5}{*}{Qwen3-4B-Instruct} & ICR & 31.55 & 33.44 & 45.48 \\
     & QRHead & 45.63 & 47.35 & 56.24 \\
     & CoRe-R & 40.23 & 42.10 & 50.92 \\
     & LOCOS & 45.33 & 47.03 & 55.12 \\
     & OVHead & \textbf{47.74} & \textbf{49.44} & \textbf{56.66} \\
    \midrule
    \multirow{5}{*}{Llama-3.1-8B-Instruct} & ICR & 40.38 & 42.32 & 50.18 \\
     & QRHead & 44.21 & 45.88 & 53.89 \\
     & CoRe-R & 42.05 & 43.70 & 52.07 \\
     & LOCOS & 44.17 & 45.72 & 53.16 \\
     & OVHead & \textbf{47.46} & \textbf{48.94} & \textbf{55.68} \\
    \bottomrule
  \end{tabular}%
  }
\end{table}

\subsection{Main Reranking Results}
\label{sec:main_results}

\paragraph{Standard Reranking on BEIR.}
\cref{tab:main_beir} presents the reranking results across the 11 BEIR datasets.
OVHead achieves the highest average NDCG@10 on all three backbones, reaching 49.33 on SmolLM3-3B, 53.44 on Qwen3-4B-Instruct, and 53.30 on Llama-3.1-8B-Instruct.
Among the attention-only baselines, selecting $K = 16$ heads (QRHead and CoRe-R) improves over using all heads (ICR) on the 4B and 8B models, with the two methods reaching similar averages of 52.52 and 52.27 on Qwen3-4B-Instruct. On SmolLM3-3B, all three QK methods fall below BM25 on MS~MARCO and DBPedia.
LOCOS improves over the QK baselines on SmolLM3-3B at 48.06, but underperforms QRHead on both Qwen3-4B-Instruct (51.24 vs.\ 52.52) and Llama-3.1-8B-Instruct (51.12 vs.\ 51.86). Summing signed OV projections onto output token embeddings is therefore unstable across model scales, whereas OVHead consistently outperforms both the QK baselines and LOCOS on all three backbones.

At the dataset level, the magnitude of improvement depends on task structure. Compared with QRHead, gains are marginal on short lexical-matching tasks such as NFCorpus and MS~MARCO, and QK baselines remain slightly stronger on claim verification (FEVER), where the query already states the full proposition to verify. In contrast, we see larger improvements on open-domain QA and long-document tasks such as Covid, DBPedia, NQ, News, and Robust04, with NDCG@10 on Qwen3-4B-Instruct rising from 77.03 to 80.36 on Covid and from 58.52 to 63.70 on News. In these tasks, the query asks for missing facts rather than restating a claim, so passages that repeat query terms without providing the answer receive high QK attention but low OV scores.

\paragraph{Reasoning-Intensive Reranking on BRIGHT-Pro.}
On standard BEIR benchmarks, queries and relevant passages still share frequent keywords, so where heads look often coincides with what they use. BRIGHT-Pro removes this lexical overlap, and \cref{tab:bright_pro} shows that the advantage of OVHead over QK baselines widens across all three backbones and all evaluation metrics. In particular, OVHead's NDCG@10 gain over QRHead increases from 0.92 on BEIR to 2.11 on Qwen3-4B-Instruct, reaching 47.74 compared with 45.63, and from 1.44 to 3.25 on Llama-3.1-8B-Instruct, reaching 47.46 compared with 44.21. Compared with CoRe-R, the margin reaches 7.51 points on Qwen3-4B-Instruct and 5.41 points on Llama-3.1-8B-Instruct. OVHead also consistently improves $\alpha$-NDCG@10 and A-Recall@10. These results suggest that OVHead provides greater value when relevant passages supply indirect reasoning evidence without sharing query keywords.

\subsection{Multi-Round Agentic Search}
\label{sec:agentic}

\begin{table*}[t]
  \centering
  \caption{Multi-round agentic search on BRIGHT-Pro with BM25 or dense (Qwen3-Embedding-4B) top-100 initial retrieval per round. QRHead and OVHead use Qwen3-4B-Instruct ($K = 16$). Best score per agent and retriever in \textbf{bold}.}
  \label{tab:agentic}
  \small
  \setlength{\tabcolsep}{4.8pt}
  \renewcommand{\arraystretch}{1.0}
  \resizebox{\textwidth}{!}{%
  \begin{tabular}{lllccccccccc}
    \toprule
    \multirow{2}{*}{Search Agent} & \multirow{2}{*}{Retriever} & \multirow{2}{*}{Reranker} & \multicolumn{4}{c}{Fixed-Round ($R = 3$)} & \multicolumn{5}{c}{Adaptive-Round ($R \le 5$)} \\
    \cmidrule(lr){4-7} \cmidrule(lr){8-12}
     & & & $\alpha$-NDCG@15 & A-Rec@15 & Asp.\ Cov. & OQ & Avg.\ $R$ & $\alpha$-NDCG@10 & A-Rec@25 & Asp.\ Cov. & OQ \\
    \midrule
    \multirow{8}{*}{Qwen3-4B-Instruct} & \multirow{4}{*}{BM25} & No Reranker & 39.03 & 51.02 & 57.11 & 2.76 & 2.83 & 37.46 & 49.91 & 54.63 & 2.66 \\
     & & Jina-Reranker-v3.5 & 49.50 & 61.33 & \textbf{63.69} & \textbf{3.01} & 2.83 & 48.58 & 60.28 & \textbf{62.10} & \textbf{2.95} \\
     & & QRHead & 48.94 & 62.86 & 62.78 & 2.98 & 2.82 & 47.85 & 61.56 & 59.83 & 2.81 \\
     & & OVHead & \textbf{51.79} & \textbf{65.48} & 62.86 & 2.99 & 2.82 & \textbf{50.85} & \textbf{64.61} & 61.32 & 2.88 \\
    \cmidrule(lr){2-12}
     & \multirow{4}{*}{Dense} & No Reranker & 43.31 & 54.45 & 59.10 & 2.85 & 2.89 & 43.17 & 54.45 & 58.46 & 2.79 \\
     & & Jina-Reranker-v3.5 & 46.61 & 56.81 & 64.84 & 3.03 & 2.88 & 46.30 & 56.74 & 60.76 & 2.86 \\
     & & QRHead & 49.44 & 62.27 & 62.79 & 3.03 & 2.79 & 48.73 & 61.55 & 62.04 & 2.92 \\
     & & OVHead & \textbf{54.75} & \textbf{66.00} & \textbf{65.17} & \textbf{3.06} & 2.79 & \textbf{53.70} & \textbf{65.00} & \textbf{62.93} & \textbf{2.98} \\
    \midrule
    \multirow{8}{*}{LFM3-1.7B} & \multirow{4}{*}{BM25} & No Reranker & 33.43 & 45.82 & 47.39 & 2.36 & 4.92 & 32.31 & 53.62 & 50.72 & 2.37 \\
     & & Jina-Reranker-v3.5 & 41.62 & 54.18 & 52.00 & 2.50 & 4.85 & 40.72 & 61.23 & 54.70 & 2.55 \\
     & & QRHead & 42.70 & 56.69 & \textbf{53.77} & 2.54 & 4.89 & 41.73 & 63.43 & 56.28 & 2.58 \\
     & & OVHead & \textbf{44.87} & \textbf{57.40} & 53.62 & \textbf{2.58} & 4.85 & \textbf{43.50} & \textbf{64.33} & \textbf{57.02} & \textbf{2.62} \\
    \cmidrule(lr){2-12}
     & \multirow{4}{*}{Dense} & No Reranker & 34.53 & 45.63 & 53.90 & 2.55 & 4.92 & 34.55 & 53.21 & 51.56 & 2.47 \\
     & & Jina-Reranker-v3.5 & 39.34 & 51.03 & 54.08 & 2.52 & 4.87 & 38.01 & 55.67 & 54.93 & 2.55 \\
     & & QRHead & 45.01 & 57.89 & 55.40 & 2.56 & 4.85 & 43.97 & 62.99 & 56.24 & 2.58 \\
     & & OVHead & \textbf{47.38} & \textbf{60.78} & \textbf{58.04} & \textbf{2.66} & 4.92 & \textbf{46.54} & \textbf{68.50} & \textbf{59.80} & \textbf{2.74} \\
    \bottomrule
  \end{tabular}%
  }
\end{table*}

\textbf{Experiment Setting.} Single-turn reranking scores passages for a fixed query. In agentic search, an LLM agent issues sub-queries across rounds based on retrieved passages, so early ranking errors can mislead later rounds. We evaluate OVHead on BRIGHT-Pro agentic search~\citep{zhao2026brightpro} under its official Fixed-Round ($R = 3$) and Adaptive-Round ($R \le 5$, self-stopping) protocols. Each round retrieves top-100 passages (BM25 or dense Qwen3-Embedding-4B~\citep{zhang2025qwen3emb}) and returns the top-5 after reranking. We pair two agents of different architectures and scales, Qwen3-4B-Instruct and LFM3-1.7B~\citep{liquidai2026lfm3}, with four options: No Reranker, the strongest supervised reranker Jina-Reranker-v3.5~\citep{nasika2026jinarerankerv35} (\cref{tab:supervised}), QRHead, and OVHead (both using Qwen3-4B-Instruct). Alongside accumulated retrieval ($\alpha$-NDCG, A-Recall), we report aspect coverage (Asp.\ Cov.) and answer quality (OQ, 1--5) judged by DeepSeek-V4.1-Flash~\citep{deepseekai2026flash}.

\textbf{Results.} \cref{tab:agentic} shows that OVHead improves both multi-round evidence retrieval and final answer quality. Under BM25, OVHead achieves the highest retrieval scores in all four settings, ahead of both QRHead and the supervised Jina-Reranker-v3.5. On Qwen3-4B-Instruct, its $\alpha$-NDCG gain over QRHead widens from 2.09 in single-turn reranking (\cref{tab:bright_pro}) to 2.85 in Fixed-Round (51.79 vs.\ 48.94) and 3.00 in Adaptive-Round (50.85 vs.\ 47.85). Early reasoning evidence helps the agent form better follow-up sub-queries.

Under dense retrieval, OVHead's advantage widens further. While Jina-Reranker-v3.5 struggles to improve over dense candidates on these reasoning-intensive queries, OVHead ranks first on every retrieval and answer-quality metric across both agents and protocols. It reaches 54.75 $\alpha$-NDCG@15 and 3.06 OQ on Qwen3-4B-Instruct (Fixed-Round), and lifts the smaller LFM3-1.7B agent to 68.50 A-Recall@25 and 2.74 OQ in Adaptive-Round.

\subsection{Mechanistic Analysis: Looking vs.\ Using}
\label{sec:mechanistic}

\begin{figure}[t]
  \centering
  \includegraphics[width=0.99\columnwidth]{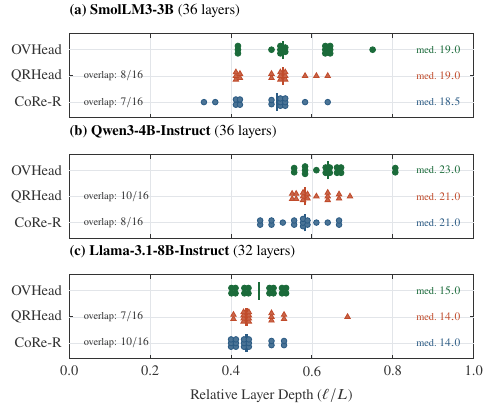}
  \vspace{-0.1in}
  \caption{Relative layer depth ($\ell / L$) of the $K = 16$ heads selected on NQ across three backbones. Markers show heads, vertical bars mark medians, and left labels give overlap with OVHead.}
  \label{fig:head_depth}
  \vspace{-0.08in}
\end{figure}

\textbf{Head Overlap and Layer Depth.}
We first examine whether scoring OV usage selects a different set of attention heads from scoring QK attention, and where these heads reside across layers. \cref{fig:head_depth} plots the layer distribution of the $K = 16$ heads selected on NQ across all three backbones. First, OVHead shares only 7 to 10 of its 16 heads with QRHead and CoRe-R across models, so roughly half of the selected heads change when moving from QK attention to OV attribution. Second, while all three methods concentrate in middle-to-upper layers and avoid both shallow and final layers, OVHead consistently selects deeper heads within this band. On Qwen3-4B-Instruct, the median selected layer rises from 21.0 under QRHead and CoRe-R to 23.0 under OVHead, with 10 of 16 heads in layers 23--29 compared with 6 for QRHead; on Llama-3.1-8B-Instruct, it similarly rises from 14.0 to 15.0. By contrast, selecting heads via QK attention on the same generated answer tokens (Appendix~\ref{app:hyperparam}) stays at median layer 21.0 on Qwen3-4B-Instruct and 14.0 on Llama-3.1-8B-Instruct. The shift toward deeper layers therefore comes from OV attribution itself, consistent with deeper middle-to-late layers writing retrieved facts into the output representation.

\begin{table}[t]
  \centering
  \caption{Effect of disabling selected attention heads on Qwen3-4B-Instruct across BRIGHT-Pro. Larger $\Delta\text{NLL}_{\mathrm{gen}}$ and $\text{KL}_{\mathrm{gen}}$ indicate stronger disruption to answer generation.}
  \label{tab:causal_ablation}
  \small
  \setlength{\tabcolsep}{4.2pt}
  \renewcommand{\arraystretch}{1.08}
  \begin{tabular}{lccc}
    \toprule
    Disabled Head Set & Heads & $\Delta\text{NLL}_{\mathrm{gen}}$ ($\uparrow$) & $\text{KL}_{\mathrm{gen}}$ ($\uparrow$) \\
    \midrule
    Layer-Matched Random & 16 & $+0.25$ & 0.22 \\
    QRHead & 16 & $+0.59$ & 0.55 \\
    OVHead & 16 & $\mathbf{+0.80}$ & \textbf{0.76} \\
    \midrule
    Unique to QRHead & 7 & $+0.19$ & 0.19 \\
    Unique to OVHead & 7 & $\mathbf{+0.22}$ & \textbf{0.21} \\
    \bottomrule
  \end{tabular}
  \vspace{-0.08in}
\end{table}

\textbf{Role of Selected Heads in Answer Generation.}
The comparison above shows that OVHead selects different and deeper heads than QRHead, but does not establish whether the LLM relies more on OVHead's heads when generating answers. To examine this, we disable a target set of heads on Qwen3-4B-Instruct across the BRIGHT-Pro test set in \cref{tab:causal_ablation}. To disable a head without shifting the layer's activation scale, we replace its output at every step with a fixed vector averaged over unrelated held-out queries, so the head can no longer pass any information from the current passages or query while the remaining 1,136 heads stay unchanged. Under teacher forcing on the clean generated answer tokens, we measure the increase in negative log-likelihood $\Delta\text{NLL}_{\mathrm{gen}}$ and the KL divergence $\text{KL}_{\mathrm{gen}}$ from the unmodified next-token distribution, where larger values indicate stronger disruption to answer generation. We compare 16 random heads from the same layer span, the 16 QRHead heads, the 16 OVHead heads, and the 7 non-overlapping heads unique to each method.

\cref{tab:causal_ablation} shows that disabling either QRHead or OVHead disrupts answer generation much more than disabling layer-matched random heads. Between the two methods, disabling the 16 OVHead heads raises $\Delta\text{NLL}_{\mathrm{gen}}$ to $+0.80$, compared with $+0.59$ for QRHead, and increases $\text{KL}_{\mathrm{gen}}$ from 0.55 to 0.76. Even when keeping the 9 shared heads intact, disabling the 7 heads unique to OVHead causes greater degradation than disabling the 7 heads unique to QRHead, reaching $+0.22$ versus $+0.19$ in $\Delta\text{NLL}_{\mathrm{gen}}$. These results suggest that the heads selected by OVHead play a larger role in generating the answer than those selected by QK attention alone.

\begin{table}[t]
  \centering
  \caption{Reranking performance (NDCG@10 $\times 100$) on Qwen3-4B-Instruct across BRIGHT-Pro, grouped by the factual alignment of the generated answer with the reference answer.}
  \label{tab:answer_quality}
  \small
  \setlength{\tabcolsep}{4.2pt}
  \renewcommand{\arraystretch}{1.08}
  \resizebox{\columnwidth}{!}{%
  \begin{tabular}{lccccc}
    \toprule
    Answer Quality & BM25 & QRHead & CoRe-R & LOCOS & OVHead \\
    \midrule
    Incorrect (16.7\%) & 25.08 & \textbf{35.33} & 31.18 & 30.22 & 34.59 \\
    Partial (43.7\%) & 32.82 & 45.07 & 39.72 & 43.90 & \textbf{46.10} \\
    Correct (39.6\%) & 38.09 & 50.93 & 44.90 & 53.60 & \textbf{55.43} \\
    \bottomrule
  \end{tabular}%
  }
\end{table}

\begin{figure}[t]
  \centering
  \setlength{\fboxsep}{4pt}
  \fbox{%
    \begin{minipage}{0.945\columnwidth}
      \footnotesize
      \textbf{Query (StackOverflow):} Container on custom network -- can't reach from host machine. I created two Docker images \dots\ One is a simple Flask application \dots\ and the other is a PostgreSQL.\\[2pt]
      \textbf{Generated Answer:} \emph{``The Flask container can be reached from the host machine when it is configured to bind''}
      \par\vspace{2pt}\hrule\vspace{2.5pt}
      \textbf{Distractor Passage} \hfill \textrm{QRHead: \textbf{\#1} $\to$ OVHead: \#7}\\
      \emph{``Optimizing \underline{Flask} Applications in \underline{Docker}: Boosting \underline{SQL} Performance \dots\ When running a \underline{Flask} \underline{app} inside \underline{Docker}, one common bottleneck occurs at the \underline{database} layer \dots''}\\
      {\scriptsize High QK attention on repeated query terms, but \texttt{app}, \texttt{database}, and \texttt{SQL} have net OV $\le 0$ (passage positive OV score: $0.018$).}
      \par\vspace{2pt}\hrule\vspace{2.5pt}
      \textbf{Relevant Passage} \hfill \textrm{QRHead: \#97 $\to$ OVHead: \textbf{\#1}}\\
      \emph{``How can I change the host and port that the flask command uses? \dots\ \texttt{flask run} still runs on the default \texttt{127.0.0.1:8000} \dots\ Never \textbf{expose} the dev server to the \textbf{outside} (such as \textbf{binding} to \textbf{0.0.0.0}).''}\\
      {\scriptsize Zero mention of Docker or PostgreSQL, but strong positive OV updates on \texttt{binding} and \texttt{0.0.0.0} (passage positive OV score: $0.047$).}
    \end{minipage}%
  }
  \caption{Case study on BRIGHT-Pro (Qwen3-4B-Instruct). Underlined words attract high QK attention via keyword overlap; bold words contribute strong positive OV updates toward the generated answer.}
  \label{fig:case_study}
  \vspace{-0.08in}
\end{figure}

\textbf{Sensitivity to Generated Answer Quality.}
Because OVHead extracts the answer direction from the model's own generated answer, we next ask whether reranking breaks down when the frozen LLM produces an incomplete or wrong answer. Using DeepSeek-V4.1-Flash~\citep{deepseekai2026flash} as an LLM judge against BRIGHT-Pro's reference answers~\citep{zhao2026brightpro}, we group the BRIGHT-Pro test queries on Qwen3-4B-Instruct into Correct, Partial, and Incorrect generations in \cref{tab:answer_quality}.

\cref{tab:answer_quality} shows that OVHead remains effective even when the generated answer is incomplete. On the 83.3\% of queries where generation is Correct or Partial, OVHead outperforms all baselines, reaching 55.43 versus 50.93 for QRHead in the Correct group and 46.10 versus 45.07 in the Partial group. A complete answer is therefore unnecessary as long as the generated tokens capture relevant evidence. The Incorrect group (16.7\% of queries) marks the boundary condition of OVHead. In these cases, the model either claims that the passages lack relevant information or generates an incorrect answer, so the resulting answer direction is no longer helpful. Even then, OVHead reaches 34.59, falling only 0.74 points below query-time QRHead at 35.33 and avoiding the drop to 30.22 seen in LOCOS.

\textbf{Case Study.}
\cref{fig:case_study} illustrates looking versus using on a BRIGHT-Pro StackOverflow query about reaching a Dockerized Flask service from the host. QRHead ranks an SQL tutorial first due to repeated query terms (\texttt{Docker}, \texttt{Flask}, \texttt{database}) while placing the relevant passage at rank 97. When generating the answer about host binding, those repeated tutorial terms receive zero or negative OV scores, whereas \texttt{binding} and \texttt{0.0.0.0} in the relevant passage contribute strong positive OV updates (0.047 vs.\ 0.018), lifting it from rank 97 to rank 1.

\subsection{Ablation Studies}
\label{sec:ablations}

\begin{table}[t]
  \centering
  \caption{Ablation of OVHead components (11-BEIR average NDCG@10 $\times 100$) on Qwen3-4B-Instruct and Llama-3.1-8B-Instruct.}
  \label{tab:ablation}
  \small
  \begin{tabular}{lcc}
    \toprule
    Variant & Qwen & Llama \\
    \midrule
    OVHead & \textbf{53.44} & \textbf{53.30} \\
    \midrule
    w/o Empty-Context Subtraction & 53.39 & 52.98 \\
    w/o Positive Filtering & 50.02 & 50.42 \\
    \bottomrule
  \end{tabular}%
\end{table}

\begin{table}[t]
  \centering
  \caption{Comparison with supervised rerankers on BRIGHT-Pro (NDCG@10 $\times 100$) under lexical (BM25 top-100) and dense (Qwen3-Embedding-4B top-100) initial retrieval.}
  \label{tab:supervised}
  \small
  \setlength{\tabcolsep}{7pt}
  \renewcommand{\arraystretch}{1.0}
  \begin{tabular}{lcc}
    \toprule
    Method & BM25 & Dense \\
    \midrule
    Initial Retrieval & 33.40 & 39.72 \\
    \midrule
    \multicolumn{3}{l}{\textit{Supervised Rerankers}} \\
    BGE-Reranker-v2-M3 & 33.75 & 26.88 \\
    Qwen3-Reranker-0.6B & 42.39 & 28.60 \\
    mxbai-rerank-large-v2 & 42.37 & 32.02 \\
    Jina-Reranker-v3.5 & \textbf{48.13} & 39.31 \\
    Qwen3-Reranker-4B & 47.88 & 39.02 \\
    \midrule
    \multicolumn{3}{l}{\textit{Training-Free}} \\
    QRHead & 45.63 & 49.78 \\
    OVHead & 47.74 & \textbf{53.34} \\
    \bottomrule
  \end{tabular}
  \vspace{-0.2in}
\end{table}

\textbf{Core Components.}
\cref{tab:ablation} ablates the two components addressing our core challenges on 11 BEIR datasets: using $\mathbf{h}_{\mathrm{doc},t}$ directly without subtracting $\mathbf{h}_{\mathrm{empty},t}$ (w/o Empty-Context Subtraction) and summing signed OV projections instead of keeping only positive values (w/o Positive Filtering). Removing either component lowers performance on both models. Positive filtering has the largest effect, dropping NDCG@10 by 3.42 points on Qwen3-4B-Instruct (53.44 to 50.02) and 2.88 on Llama-3.1-8B-Instruct (53.30 to 50.42), as negative scores on unrelated tokens otherwise offset positive answer-token scores; this also explains why LOCOS underperforms in \cref{tab:main_beir}.

\textbf{Comparison with Supervised Rerankers.}
\cref{tab:supervised} compares OVHead (Qwen3-4B-Instruct) on BRIGHT-Pro against five supervised rerankers~\citep{chen2024m3,zhang2025qwen3emb,li2025prorank,nasika2026jinarerankerv35} on BM25 and dense top-100 candidates (full metrics in Appendix~\ref{app:supervised_details}). On BM25, OVHead reaches 47.74 without training, beating three supervised models and nearly matching Qwen3-Reranker-4B (47.88) and Jina-Reranker-v3.5 (48.13). On dense candidates, all five supervised rerankers fall below initial retrieval (39.72), whereas QRHead and OVHead rise to 49.78 and 53.34 (14.03 points above the best supervised reranker). In the BM25 pool, many candidates only share keywords with the query and are easy for supervised rerankers to rule out. With a dense retrieval pool, however, most candidates are already on the same topic. Supervised rerankers struggle to tell which ones provide the needed reasoning clues~\citep{rethinkrerank2021,su2025bright}. Training-free methods using a frozen LLM handle these cases better, and OVHead widens its margin over QRHead from 2.11 to 3.56 points by scoring which passages actually help form the answer.

\textbf{Robustness Analyses.}
Appendix~\ref{app:ablations} reports five additional checks: (i)~BEIR saturates by $T = 16$ and $K = 16$, with $K = 4$ (52.64) already beating QRHead at $K = 16$ (52.52) (Appendix~\ref{app:hyperparam}); (ii)~selected heads transfer across BEIR and BRIGHT-Pro without recalibration (Appendix~\ref{app:head_transfer}); (iii)~OVHead leads all training-free methods on Qwen3-Embedding-0.6B and 4B dense candidates (Appendix~\ref{app:dense}); (iv)~OVHead achieves the highest mean NDCG@10 across passage orders (Appendix~\ref{app:order}); and (v)~OVHead leads across pool sizes $M \in \{20, 50, 100, 200\}$ on BRIGHT-Pro (Appendix~\ref{app:depth}).

\section{Conclusion}
\label{sec:conclusion}

We introduced OVHead, a training-free LLM reranker that scores candidate passages by how much selected attention heads contribute to the model's answer through the output-value (OV) circuit. Across three open-weight LLM families, OVHead consistently outperforms training-free baselines on BEIR and BRIGHT-Pro, and improves multi-round agentic search over both attention-based and supervised rerankers. Mechanistic analyses confirm that OVHead identifies deeper attention heads whose outputs directly support answer generation. OVHead relies on white-box access to hidden states and at least partially relevant generated answers; extending OV attribution to per-query head selection and longer contexts remains future work.

\section*{AI Use Statement}

Large language models were used to assist with language polishing, LaTeX formatting, and writing helper scripts for data processing and plotting. All research ideas, experimental designs, empirical results, and final text were produced, verified, and approved by the authors, who take full responsibility for the entire content of this paper.

\section*{Impact Statement}

This paper presents work whose goal is to advance the field of Machine Learning, specifically information retrieval and training-free passage reranking with large language models. Better reranking can reduce irrelevant context in retrieval-augmented generation and agentic search systems. We do not foresee specific negative societal consequences beyond the general considerations associated with deploying large language models in information access systems.


\bibliography{main}
\bibliographystyle{icml2027}

\newpage
\appendix
\onecolumn

\section{Prompt Templates}
\label{app:prompt}
We provide the exact prompt templates used in our experiments below, wrapped in each backbone's standard chat template. For OVHead and generation-based variants, we use the following prompt:
\begin{quote}
\small\ttfamily
Here are some paragraphs:\\[4pt]
[document 1] \{passage 1\}\\
...\\
{[document $M$]} \{passage $M$\}\\[4pt]
Please identify the specific information in the paragraphs above that answers the following query. Respond with a concise factual summary in one sentence, without citations, document numbers, quotation marks, or formatting.\\
Query: \{query\}
\end{quote}
In the query-only forward pass $[q; y_{<t}]$, we omit the header and passage block (\texttt{Here are some paragraphs:\ ...\ [document $M$]}) while keeping the instruction, query, and generated answer tokens $y_{<t}$ identical. For query-time QK baselines (ICR, QRHead, and CoRe-R), we follow \citet{chen2025icr} and \citet{zhang2025qrhead} and use the prompt:
\begin{quote}
\small\ttfamily
Here are some paragraphs:\\[4pt]
[document 1] \{passage 1\}\\
...\\
{[document $M$]} \{passage $M$\}\\[4pt]
Please find information that is relevant to the following query in the paragraphs above.\\
Query: \{query\}
\end{quote}
In both templates, null-query calibration replaces \texttt{\{query\}} with \texttt{"N/A"}.

\section{Efficiency Analysis}
\label{app:efficiency}

\cref{tab:app_efficiency} reports the average per-query reranking latency on TREC-COVID (BM25 top-100 passages) using Qwen3-4B-Instruct on a single NVIDIA RTX 3090 GPU. Although OVHead generates a short answer and runs an extra forward pass without passages, its latency of 12.16~s stays close to attention-only baselines (11.23--11.53~s) and matches LOCOS at 12.15~s. Most of the runtime goes into encoding the 100 candidate passages once. Generating up to 16 answer tokens reuses the cached passage states, and the forward pass without passages processes only the query and generated tokens.

\begin{table}[ht]
  \centering
  \caption{End-to-end per-query reranking latency on Qwen3-4B-Instruct (TREC-COVID, BM25 top-100 passages, single RTX 3090 GPU).}
  \label{tab:app_efficiency}
  \small
  \begin{tabular}{lc}
    \toprule
    Method & Latency (s / query) \\
    \midrule
    ICR~\citep{chen2025icr} & 11.53 \\
    QRHead~\citep{zhang2025qrhead} & 11.24 \\
    CoRe-R~\citep{tran2025core} & 11.23 \\
    LOCOS~\citep{gema2026locos} & 12.15 \\
    OVHead & 12.16 \\
    \bottomrule
  \end{tabular}
\end{table}

\section{Additional Ablation and Robustness Studies}
\label{app:ablations}

This section provides the full multi-metric breakdown for supervised rerankers along with additional robustness evaluations on decoding length and head budget, head transferability, dense initial retrievers, candidate passage ordering, and candidate pool depth.

\subsection{Sensitivity to Decoding Length and Head Budget}
\label{app:hyperparam}

\begin{figure}[ht]
  \centering
  \includegraphics[width=0.72\textwidth]{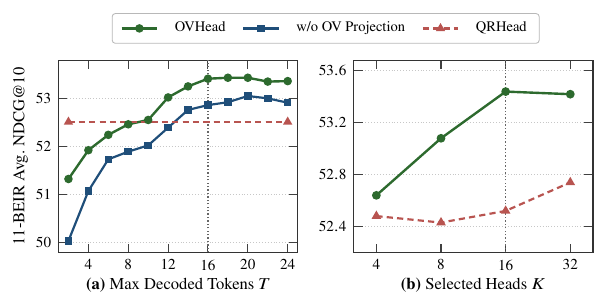}
  \vspace{-0.06in}
  \caption{Hyperparameter sensitivity on Qwen3-4B-Instruct across the 11 BEIR datasets. (a)~Varying maximum decoded tokens $T$ (dotted vertical line marks default $T = 16$). (b)~Varying selected heads $K$ (default $K = 16$).}
  \label{fig:hyperparam}
\end{figure}

We examine how many decoded tokens $T$ and selected heads $K$ OVHead requires on Qwen3-4B-Instruct across the 11 BEIR datasets (\cref{fig:hyperparam}). In \cref{fig:hyperparam}a, average NDCG@10 rises steadily from 51.33 at $T = 2$ to 53.44 at $T = 16$ and levels off thereafter. Decoding only two tokens is too short because the model often repeats words from the query before generating the answer itself, whereas 16 tokens suffice to capture the core answer terms at minimal latency cost. Across the entire range of $T$, OVHead remains consistently above w/o OV Projection (scoring the same generated answer tokens with calibrated QK attention). In \cref{fig:hyperparam}b, OVHead outperforms QRHead at every head budget $K$. With $K = 4$ heads, OVHead reaches 52.64 and already exceeds QRHead at $K = 16$ (52.52), while performance stabilizes around $K = 16$ out of the 1,152 heads in Qwen3-4B-Instruct. These results show that passage usage is concentrated in a small subset of heads and requires only a brief generated answer.

\subsection{Full Multi-Metric Comparison with Supervised Rerankers}
\label{app:supervised_details}

\cref{tab:app_supervised} expands \cref{tab:supervised} in the main text with all three evaluation metrics (NDCG@10, $\alpha$-NDCG@10, and A-Recall@10) on BRIGHT-Pro under both BM25 and Qwen3-Embedding-4B top-100 initial retrieval. On dense candidates, OVHead improves over all five supervised rerankers across every metric, including a 13.26-point gain in A-Recall@10 over Qwen3-Reranker-4B, reaching 65.39 compared with 52.13.

\begin{table}[ht]
  \centering
  \caption{Full multi-metric comparison with supervised rerankers on BRIGHT-Pro. Training-free methods use Qwen3-4B-Instruct ($K = 16$).}
  \label{tab:app_supervised}
  \small
  \begin{tabular}{lcccccc}
    \toprule
    \multirow{2}{*}{Method} & \multicolumn{3}{c}{BM25 Top-100} & \multicolumn{3}{c}{Qwen3-Embedding-4B Top-100} \\
    \cmidrule(lr){2-4} \cmidrule(lr){5-7}
     & NDCG@10 & $\alpha$-NDCG@10 & A-Rec@10 & NDCG@10 & $\alpha$-NDCG@10 & A-Rec@10 \\
    \midrule
    Initial Retrieval & 33.40 & 35.27 & 41.35 & 39.72 & 41.52 & 49.69 \\
    \midrule
    \multicolumn{7}{l}{\textit{Supervised Rerankers}} \\
    BGE-Reranker-v2-M3 & 33.75 & 35.37 & 44.20 & 26.88 & 28.39 & 35.83 \\
    Qwen3-Reranker-0.6B & 42.39 & 43.89 & 53.89 & 28.60 & 30.64 & 40.08 \\
    mxbai-rerank-large-v2 & 42.37 & 44.58 & 53.70 & 32.02 & 34.60 & 44.13 \\
    Jina-Reranker-v3.5 & \textbf{48.13} & \textbf{49.75} & 58.44 & 39.31 & 41.46 & 51.15 \\
    Qwen3-Reranker-4B & 47.88 & 49.53 & \textbf{59.24} & 39.02 & 41.21 & 52.13 \\
    \midrule
    \multicolumn{7}{l}{\textit{Training-Free (Qwen3-4B-Instruct)}} \\
    QRHead & 45.63 & 47.35 & 56.24 & 49.78 & 51.48 & 62.55 \\
    OVHead & 47.74 & 49.44 & 56.66 & \textbf{53.34} & \textbf{55.13} & \textbf{65.39} \\
    \bottomrule
  \end{tabular}
\end{table}

\subsection{Cross-Benchmark Head Transfer}
\label{app:head_transfer}

To test whether OVHead depends on in-domain calibration queries, we evaluate a $2 \times 2$ cross-transfer setup between the held-out Natural Questions set and the BRIGHT-Pro head-selection split (20 queries per domain) on SmolLM3-3B and Qwen3-4B-Instruct (\cref{tab:app_transfer}). On the 11 BEIR datasets, OVHead heads selected on BRIGHT-Pro perform nearly identically to heads selected on NQ: 53.43 versus 53.44 on Qwen3-4B-Instruct, and 49.20 versus 49.33 on SmolLM3-3B. Conversely, on BRIGHT-Pro, applying NQ-selected OVHead heads directly reaches 46.82 on Qwen3-4B-Instruct, outperforming QRHead even when QRHead selects heads on BRIGHT-Pro itself at 45.63.

\begin{table}[ht]
  \centering
  \caption{Cross-benchmark head transferability (NDCG@10 $\times 100$) between NQ and BRIGHT-Pro head-selection sets ($K = 16$).}
  \label{tab:app_transfer}
  \small
  \begin{tabular}{llcc}
    \toprule
    Backbone & Method (Head Source) & 11-BEIR Avg. & BRIGHT-Pro Avg. \\
    \midrule
    \multirow{4}{*}{SmolLM3-3B} & QRHead (NQ) & 45.11 & 40.31 \\
     & QRHead (BRIGHT-Pro) & 43.30 & 40.25 \\
     & OVHead (NQ) & \textbf{49.33} & 40.46 \\
     & OVHead (BRIGHT-Pro) & 49.20 & \textbf{41.62} \\
    \midrule
    \multirow{4}{*}{Qwen3-4B-Instruct} & QRHead (NQ) & 52.52 & 43.88 \\
     & QRHead (BRIGHT-Pro) & 52.24 & 45.63 \\
     & OVHead (NQ) & \textbf{53.44} & 46.82 \\
     & OVHead (BRIGHT-Pro) & 53.43 & \textbf{47.74} \\
    \bottomrule
  \end{tabular}
\end{table}

\subsection{Reranking Dense Initial Candidates}
\label{app:dense}

To verify that OVHead's advantage over training-free baselines holds beyond lexical BM25 candidates, we evaluate all five training-free methods on BRIGHT-Pro using top-100 candidates from two dense embedding models of different scales: Qwen3-Embedding-0.6B and Qwen3-Embedding-4B~\citep{zhang2025qwen3emb} (\cref{tab:app_dense}). Across both dense retrievers and all three metrics, OVHead achieves the best performance, reaching 48.87 NDCG@10 on Qwen3-Embedding-0.6B candidates (1.96 points above QRHead) and 53.34 NDCG@10 on Qwen3-Embedding-4B candidates (3.56 points above QRHead and 10.47 points above CoRe-R).

\begin{table}[ht]
  \centering
  \caption{Training-free reranking on dense initial candidates on BRIGHT-Pro using Qwen3-4B-Instruct ($K = 16$).}
  \label{tab:app_dense}
  \small
  \begin{tabular}{llccc}
    \toprule
    Initial Retriever & Method & NDCG@10 & $\alpha$-NDCG@10 & A-Rec@10 \\
    \midrule
    \multirow{6}{*}{Qwen3-Embedding-0.6B} & Initial Retrieval & 29.18 & 30.53 & 37.22 \\
     & ICR & 37.52 & 39.06 & 53.48 \\
     & QRHead & 46.91 & 48.46 & 57.98 \\
     & CoRe-R & 41.58 & 43.48 & 53.96 \\
     & LOCOS & 45.35 & 47.10 & 55.63 \\
     & OVHead & \textbf{48.87} & \textbf{50.36} & \textbf{59.18} \\
    \midrule
    \multirow{6}{*}{Qwen3-Embedding-4B} & Initial Retrieval & 39.72 & 41.52 & 49.69 \\
     & ICR & 40.24 & 41.55 & 58.59 \\
     & QRHead & 49.78 & 51.48 & 62.55 \\
     & CoRe-R & 42.87 & 44.80 & 57.60 \\
     & LOCOS & 49.24 & 51.13 & 61.50 \\
     & OVHead & \textbf{53.34} & \textbf{55.13} & \textbf{65.39} \\
    \bottomrule
  \end{tabular}
\end{table}

\subsection{Candidate Passage Ordering}
\label{app:order}

Listwise LLM prompts can be sensitive to the order in which candidate passages appear. Following standard practice in attention-based reranking~\citep{chen2025icr,zhang2025qrhead}, our default setup places BM25 candidates in ascending relevance order so that higher-ranked BM25 candidates sit closer to the query $q$. We compare three orderings on BRIGHT-Pro with Qwen3-4B-Instruct (\cref{tab:app_order}): descending BM25 order (Forward), ascending BM25 order (Reversed, default), and random permutation (Shuffle). Reversed BM25 works best for QRHead, LOCOS, and OVHead, and OVHead achieves the highest average across all three orderings at 45.62 NDCG@10.

\begin{table}[ht]
  \centering
  \caption{Sensitivity to candidate passage order on BRIGHT-Pro using Qwen3-4B-Instruct (NDCG@10 $\times 100$).}
  \label{tab:app_order}
  \small
  \begin{tabular}{lcccc}
    \toprule
    Method & Forward BM25 & Reversed BM25 (Default) & Random Shuffle & Mean \\
    \midrule
    ICR & 34.56 & 31.55 & 29.43 & 31.84 \\
    QRHead & 44.29 & 45.63 & \textbf{44.29} & 44.74 \\
    CoRe-R & 41.73 & 40.23 & 40.14 & 40.70 \\
    LOCOS & 42.28 & 45.33 & 41.79 & 43.13 \\
    OVHead & \textbf{44.93} & \textbf{47.74} & 44.20 & \textbf{45.62} \\
    \bottomrule
  \end{tabular}
\end{table}

\subsection{Sensitivity to Candidate Pool Depth}
\label{app:depth}

Our main experiments rerank the top $M = 100$ candidates from the first-stage retriever. To test how performance scales with the candidate pool size, we vary $M \in \{20, 50, 100, 200\}$ on BRIGHT-Pro using BM25 initial retrieval on both Qwen3-4B-Instruct and SmolLM3-3B (\cref{tab:app_depth}). As $M$ increases from 20 to 200, BM25 oracle recall rises from 39.87 to 68.51, while the mean prompt length grows from roughly 9k to 86k tokens.

Across both backbones and every candidate pool size, OVHead achieves the highest NDCG@10 among all training-free methods. On Qwen3-4B-Instruct, OVHead rises steadily from 41.35 at $M = 20$ to 47.74 at $M = 100$, and reaches 47.94 at $M = 200$ (with A-Recall@10 rising further from 56.66 to 58.25). Because moving from $M = 100$ to $M = 200$ doubles context length for only a 0.20-point NDCG@10 gain, $M = 100$ offers the best accuracy--latency trade-off. On the smaller SmolLM3-3B backbone, all methods improve up to $M = 100$ (roughly 43k tokens) and degrade at $M = 200$ (roughly 86k tokens) as the prompt exceeds the model's effective long-context range; even in this regime, OVHead remains the strongest method at 28.37 compared with 25.18 for QRHead and 16.89 for ICR.

\begin{table}[ht]
  \centering
  \caption{Sensitivity to candidate pool depth $M \in \{20, 50, 100, 200\}$ on BRIGHT-Pro using BM25 initial retrieval (NDCG@10 $\times 100$). The best score per backbone and depth is in \textbf{bold}.}
  \label{tab:app_depth}
  \small
  \begin{tabular}{llcccc}
    \toprule
    Backbone & Method & $M=20$ & $M=50$ & $M=100$ & $M=200$ \\
    \midrule
    -- & BM25 & 33.40 & 33.40 & 33.40 & 33.40 \\
    \midrule
    \multirow{5}{*}{Qwen3-4B-Instruct} & ICR & 34.03 & 33.86 & 31.55 & 32.01 \\
     & QRHead & 39.94 & 43.82 & 45.63 & 45.73 \\
     & CoRe-R & 37.44 & 39.53 & 40.23 & 40.38 \\
     & LOCOS & 40.21 & 43.13 & 45.33 & 45.23 \\
     & OVHead & \textbf{41.35} & \textbf{45.59} & \textbf{47.74} & \textbf{47.94} \\
    \midrule
    \multirow{5}{*}{SmolLM3-3B} & ICR & 36.24 & 36.33 & 36.53 & 16.89 \\
     & QRHead & 37.68 & 39.61 & 40.25 & 25.18 \\
     & CoRe-R & 36.98 & 38.69 & 39.66 & 26.81 \\
     & LOCOS & 35.24 & 37.10 & 37.46 & 26.89 \\
     & OVHead & \textbf{38.44} & \textbf{40.86} & \textbf{41.62} & \textbf{28.37} \\
    \bottomrule
  \end{tabular}
\end{table}


\end{document}